%% file: main.tex
\documentclass[letterpaper, 10 pt, conference]{ieeeconf}

\IEEEoverridecommandlockouts
\usepackage[utf8]{inputenc}
\usepackage[T1]{fontenc}
\usepackage{times}
\usepackage{graphicx}
\usepackage{booktabs}
\usepackage{tabularx}
\usepackage{multirow}
\usepackage{amsmath}
\usepackage{amssymb}
\usepackage{xcolor}
\usepackage{cite}
\usepackage{url}
\usepackage{microtype}
\usepackage{balance}
\usepackage{tikz}
\usepackage{algorithm}
\usepackage{algpseudocode}
\usepackage[bookmarks=true]{hyperref}
\usepackage[capitalize]{cleveref}
\usepackage{cuted}
\usepackage{caption}
\usetikzlibrary{arrows.meta,positioning,fit,calc,shapes.geometric}

\graphicspath{{figures/}}

\newcommand{\eg}{e.g.}
\newcommand{\ie}{i.e.}

\newcommand{\etc}{\textit{etc.}}
\newcommand{\eih}{EIH}
\title{\LARGE \bf
Embodied Interaction Harness: \\
A Real-Time Runtime for Multimodal Human--Robot Interaction
}

\author{Yunfei Liu, Youqiang Gui, Yu Li
\\ International Digital Economy Academy (IDEA)
}

\begin{document}

\maketitle
\thispagestyle{empty}
\pagestyle{empty}

% strip 会在图前插入 \stripsep（默认 15pt）；内部普通 \vspace 会被 strut 吃掉，所以用 \preCutedStrip。
\preCutedStrip{\vspace{-24pt}}
\begin{strip}
    \centering
    \includegraphics[width=\textwidth]{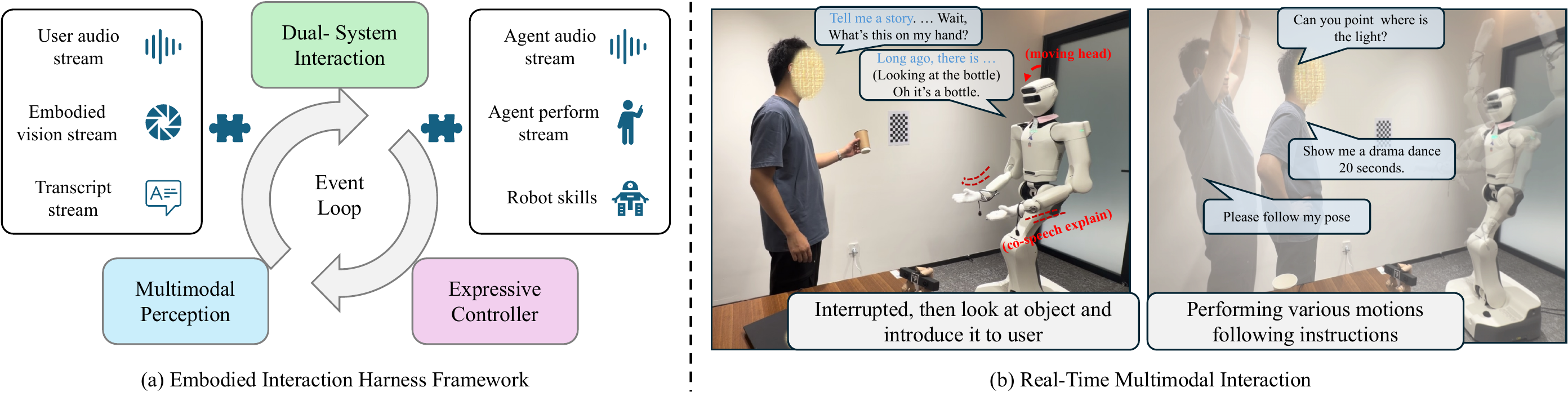}
    \captionof{figure}{We propose \textbf{\eih{}} (Embodied Interaction Harness). \eih{} maintains a global event loop that dynamically invokes the perception, interaction, and expressive-control modules in an event-driven manner (subfigure~(a)). Subfigure~(b) shows two typical real-time multimodal interaction scenarios of \eih{}.}
    \label{fig:teaser}
    % \vspace{10pt}  % 调节图片与下方摘要/正文的间距
\end{strip}

%%%%%%%%%%%%%%%%%%%%%%%%%%%%%%%%%%%%%%%%%%%%%%%%%%%%%%%%%%%%%%%%%%%%%%%%%%%%%%%%
\begin{abstract}
\input{sections/00_abstract}
\end{abstract}

%%%%%%%%%%%%%%%%%%%%%%%%%%%%%%%%%%%%%%%%%%%%%%%%%%%%%%%%%%%%%%%%%%%%%%%%%%%%%%%%
\input{sections/01_introduction}
\input{sections/02_related}

\input{sections/03_method}

\input{sections/04_experiments}

\input{sections/05_conclusion}
% \clearpage

%%%%%%%%%%%%%%%%%%%%%%%%%%%%%%%%%%%%%%%%%%%%%%%%%%%%%%%%%%%%%%%%%%%%%%%%%%%%%%%%
{\small
\balance
\bibliographystyle{IEEEtran}
\bibliography{refs}
}

\end{document}

%% file: sections/00_abstract.tex
% !TEX root = ../main.tex
Real-world social robotics is inherently multimodal, asynchronous, and interruptible. Robots must be capable of perceiving and interpreting human behaviors through visual and auditory channels, promptly providing appropriate verbal and physical feedback. On the human side, users can speak over the robot, reference new objects, or trigger safety protocols at any time, and these interactions may occur in multiple iterative loops.
Existing embodied robots still focus on manipulation or co-speech motion generation, and interaction with humans remains underexplored.
We propose EIH (Embodied Interaction Harness), a full-dulplex real-time runtime that transforms multimodal sensor streams into typed events, enacts rapid reflex policies with explicit safety and recovery mechanisms, synchronizes speech with motion, and records replayable interaction traces. EIH unifies a voice gateway, visual event sources, and actuators via a shared message bus.
On a physical humanoid, session traces compare barge-in halt and recovery against a turn-based control that forbids mid-utterance cancel; matched scripts ablate visual-event commits and the slow deliberation path.
We also propose a training-free motion realizer that produces semantically rich, speech-aligned co-speech motion and follows instructions; the system supports plug-and-play modules.
Experiments show gains in interaction fluency and robustness, with co-speech motion on the same humanoid.
% We release traces, evaluation harness, and reproducibility scripts.

%% file: sections/01_introduction.tex
% !TEX root = ../main.tex
\section{Introduction}
\label{sec:intro}

Social human--robot interaction is multimodal, asynchronous, and interruptible.
A robot must listen, speak, and move in the same loop, while a person may talk over it, point at an unnamed object, or change the goal before the current utterance ends.
These cues arrive at different rates and need not wait for a turn boundary.
When a user says ``now stop talking and introduce the object in my hand'' during robot speech, the system must (1)~distinguish a backchannel from a correction, (2)~stop undelivered speech, (3)~acknowledge briefly, (4)~reground the referent in vision, and (5)~replan motion under safety limits.
The five steps share one clock: speech cancel, visual re-grounding, and a feasible recovery must occur together, and the timing should be inspectable rather than reconstructed after the fact.

Production voice stacks optimize turn-taking~\cite{skantze2021turn}.
Vision and motion are often attached afterwards as cascaded stages, so a mid-utterance visual event is not a first-class object in the dialogue controller.
Embodied work has made rapid progress on object- and task-centric control~\cite{chi2023diffusionpolicy,shi2025hirobot}, yet the human is still treated more as a source of commands than as an always-on participant.
Multimodal agents now plan social behavior or synthesize motion~\cite{zhang2026proact}, but they leave open how perception, dialogue, and actuation should share state when frequencies differ and when an interrupt must cancel speech and motion together.
Dual-process dialogue systems separate a fast talker from a slower reasoner~\cite{christakopoulou2024talker}; they do not commit a multimodal event, jointly abort audio and joints, or gate physical intents.
The missing piece is therefore not another vision--language or text-to-motion model.
It is a sidecar runtime that hosts such models and makes interruption, synchronization, and safety explicit together.

We propose the Embodied Interaction Harness (\eih{}), a training-free runtime with respect to the models it hosts.
An always-on perception layer fuses audio, instruction, vision, and the last robot state into a typed record and commits this record only when a fused score crosses a threshold.
A fast--slow interaction layer then maps the typed record to a verbal reply and a sentence-level non-verbal description: the fast path must finish in the interaction tick, while the slow path updates shared context and may inject skills from a library.
An expressive-control layer estimates a speech-aligned duration, drives streaming text-to-motion and online retargeting, arbitrates co-speech motion against concurrent skills on disjoint body domains, and tracks the result with a jerk-limited online trajectory generator.
Modules run as replaceable microservices on a Shared Event Information Bus (SEIB), so a stronger ASR, VLM, or motion backend can be swapped without rewriting the outer loop, as illustrated in the left of \cref{fig:teaser}.

Our contributions can be summarized as follows: 
1) We propose a multi-modal full-duplex embodied interaction system, with an interruptible event runtime that commits multimodal cues on a shared stream, so modules can be swapped without rewriting the interaction loop. 
2) We design a fast--slow arbitration that answers barge-in and visual interrupts immediately, while a slower path updates context and skills without blocking the tick. 
3) We introduce a training-free speech--action coupling with a safety gate: existing motion realizers are scheduled, overwritten per body domain, and tracked under jerk limits, rather than replaced by a new generator.

%% file: sections/02_related.tex
% !TEX root = ../main.tex
\section{Related Work}
\label{sec:related}

\subsection{Multimodal Agents and Motion Generation}

Multimodal agents have moved from language-centric tool use toward embodied interaction.
Tool-augmented LLMs call external APIs~\cite{schick2023toolformer,hao2023toolkengpt,qin2024toolllm}, and ReAct interleaves reasoning with environment actions~\cite{yao2023react}.
SOLAMI is an end-to-end social vision--language--action model that drives 3D characters in VR from user speech and motion~\cite{jiang2025solami}.
Human-X synthesizes physically plausible action--reaction motion for human--avatar, human--humanoid, and human--robot settings~\cite{ji2025humanx}; it is a real-time motion stack, not a dialogue runtime.
ProAct deploys a dual-system social agent on a physical humanoid: a fast behavioral loop streams speech and gesture, and a slower cognitive loop injects proactive intentions~\cite{zhang2026proact}.
ELLSA trains a single full-duplex model to listen, look, speak, and act, including speaking-while-acting and action barge-in~\cite{wang2026end}.
These works advance reasoning, social planning, or end-to-end generation.
\eih{} is a model-agnostic runtime around such components: typed events on a shared stream, so modules at different rates share one interruptible loop rather than a new unified training-required model.

Audio-driven co-speech models generate human gesture from speech.
DiffSHEG uses diffusion for expression and gesture with long-horizon outpainting~\cite{chen2024diffsheg}.
SemTalk fuses rhythmic and semantic motion~\cite{zhang2025semtalk}.
Semantic Gesticulator retrieves semantic gesture candidates and generates rhythmic motion~\cite{zhang2024semantic}.
MIBURI is an online causal synthesizer for expressive full-body gesture~\cite{mughal2026miburi}.
\eih{} does not propose another generator: a training-free text-to-motion realizer is retargeted to the robot, then merged with skills by per-domain arbitration and a jerk-limited tracker.

\subsection{Embodied Robot--Human Interaction}

Much of embodied intelligence still targets objects and tasks---manipulation, navigation, and whole-body control~\cite{chi2023diffusionpolicy,sridhar2024nomad,fu2024mobilealoha,he2025hover,gu2025humanoid}.
Work that puts the human in the loop is often still task-centric.
Hi Robot is a hierarchical VLA that interprets complex prompts and situated verbal feedback during manipulation (\eg, ``that's not trash'')~\cite{shi2025hirobot}.
Vocal Sandbox lets users teach and compose skills through spoken dialogue, keypoints, and kinesthetic demonstrations~\cite{grannen2025vocalsandbox}.
SymBridge is an AR human-in-the-loop cyber-physical testbed for developing adaptive robot responses~\cite{chen2025symbridge}.
Turn-taking surveys such as~\cite{skantze2021turn} describe why mid-utterance cues rarely enter the robot controller as first-class events.
\eih{} does not learn a new teaching policy or VLA; it hosts perception, dialogue, and actuation so barge-in, visual re-grounding, and safe motion share one clock.

\subsection{Fast--Slow Systems}

Dual-process designs trade latency against deliberation~\cite{he2024dualprocess,zhang2025dptagent}.
Talker--Reasoner splits immediate dialogue from slower multi-step reasoning~\cite{christakopoulou2024talker}.
Thinking Machines Lab's Interaction Models pair a real-time interaction model with an asynchronous background reasoner~\cite{thinkingmachines2026interactionmodels}.
On robots, GR00T~N1 and Helix use a slower vision--language module with a faster action policy for manipulation and humanoid control~\cite{bjorck2025groot,figure2025helix}; they are VLA stacks, not social interrupt runtimes.
ProAct is the closest social dual-system~\cite{zhang2026proact}: it learns streaming, intention-conditioned motion rather than exposing event commit, joint speech--motion cancel, or a safety gate.
\eih{} keeps the same split---fast verbal and non-verbal replies, slow context and skills---but as a training-free schedule with explicit interrupt and constraint contracts.

%% file: sections/03_method.tex
% !TEX root = ../main.tex
\section{Overview}
\label{sec:overview}

\begin{figure}[hbtp]
    \centering
    \includegraphics[width=\linewidth]{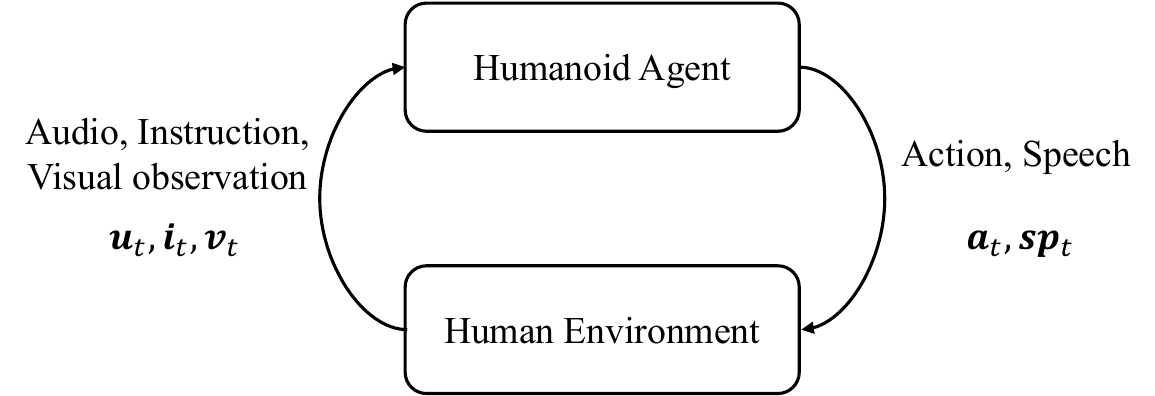}
    \caption{The conceptual loop of multimodal interaction between a humanoid agent and human environments.}
    \label{fig:formulation}
\end{figure}

We propose an Embodied Interaction Harness (\eih{}) that orchestrates multimodal models with complementary capabilities---speech, language, vision, and action models---within a unified framework, mapping them to robot actions and verbal responses. 
\eih{} is designed for asynchronous, multi-rate interaction streams. 
% Its core intermediate representation is a structured event record $T$ at time $t$. 
\eih{} runs always-on: it continuously consumes human instruction, visual observation, and robot state and yields a robot-action stream and a speech stream. The interaction loop is shown in \cref{fig:formulation}. 

\begin{figure*}[htbp]
    \centering
    \includegraphics[width=\textwidth]{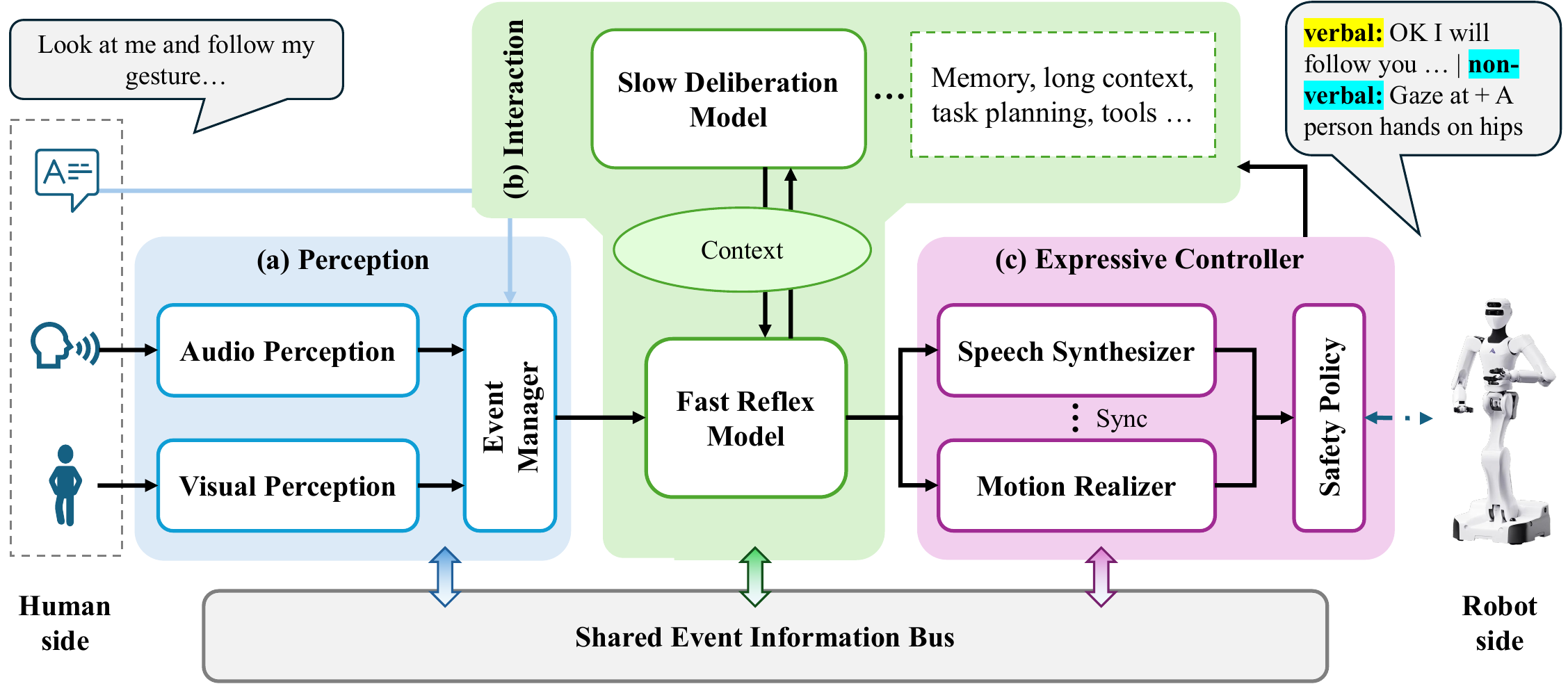}
    \caption{The overall architecture of \eih{}. Layers (a)--(c) exchange events, replies, and robot state through a Shared Event Information Bus (SEIB). The robot executes verbal and non-verbal behaviors simultaneously in response to the events.}
    \label{fig:architecture}
    % \vspace{-2mm}
  \end{figure*}

Motivated by the coupling between robot speech and motion, we leverage speech semantics to ground and coordinate the generation of motion primitives. Building on this design, we introduce an event-based architecture that integrates these modules into a training-free human--robot interaction system.
Mathematically, the overall problem formulation is:

\begin{equation}\label{eq:formulation}
    \mathbf{a}_t, \mathbf{sp}_t = \mathrm{EIH}(\mathbf{u}_t, \mathbf{i}_t, \mathbf{v}_t),
\end{equation}

\noindent where $\mathbf{a}_t$ is the robot control signal, $\mathbf{sp}_t$ is the robot speech output, $\mathbf{u}_t$ denotes the user audio, $\mathbf{i}_t$ denotes human instructions, $\mathbf{v}_t$ is the robot visual observations (\eg, scene understanding, object detection, \etc). For brevity, we omit the time index $t$ when the context is clear.

\section{\eih{} Architecture}

\cref{fig:architecture} summarizes the data flow in \eih{}, which consists of three modular layers: Perception, Interaction, and Expressive Controller.
Specifically, \eih{} continuously captures multimodal inputs---user text and speech, as well as changes in the scene or user behavior---and processes them with an \emph{event-synchronized multimodal perception} layer that yields an event activation score and a structured event record $T$. Upon event activation, a \emph{fast--slow interaction layer} maps $T$ to motion primitives and speech outputs, which a \emph{speech-action synchronized expressive control layer} subsequently converts into executable robot behavior. 
The runtime is one outer loop over these three layers, each with its own inner loop (\cref{sec:inference,alg:eih-inference}).

\subsection{Event-synchronized multimodal perception}
Given user audio $\mathbf{u}$, user instruction cues $\mathbf{i}$, and visual observations $\mathbf{v}_t$, the perception layer produces an event activation score $e \in [0,1]$ and a structured event record $T$. The perception layer contains an audio perception $\mathcal{P}_A$, an interactable vision perception $\mathcal{P}_V$, and a multimodal event fusion manager $\mathcal{F}_M$ that combines the outputs of different sensory modalities to generate the event activation score and event record. The processing pipeline of the perception layer is shown in \cref{fig:architecture} (a). The calculations of the perception layer are given by

\begin{equation}\label{eq:perception}
    e_t, T_t = \mathcal{F}_M(\mathcal{P}_A(\mathbf{u}_t), \mathbf{i}_t, \mathcal{P}_V(\mathbf{v}_t), \mathbf{s}_{t-1}),
\end{equation}
where $\mathbf{u}_t$ is the captured audio from the user. When $e_t$ exceeds a threshold, EIH commits the incoming signals as a valid interaction event and forwards $T$ to downstream modules, writing it to the SEIB.
From the interaction process, instruction cues entered as text through the user interface into the Event Manager and those obtained via audio perception $\mathcal{P}_A$ are treated uniformly by the system. 
For audio recognition and processing, we adopt a VAD~\cite{silero_vad}--ASR~\cite{iflytek_asr} cascade that converts the speech signal into text. 
For visual processing, we employ a dual-track perception module: a lightweight object detector~\cite{cheng2024yoloworld} extracts geometric attributes of scene objects, people, and faces, while a real-time interactive vision--language model~\cite{yao2026joyai} converts visual observations into semantic descriptions. This design avoids forcing all modalities to operate at the same frequency, while still yielding a synchronized event representation through the timestamp.
The fusion module $\mathcal{F}_M$ combines the outputs of the perception modules and the user prompts to generate the event record $T$. We use a lightweight LLM~\cite{qwen3.5} to perform this task, as it is computationally efficient. We use the last robot state $\mathbf{s}_{t-1}$, read from the SEIB as the latest execution feedback, as input to the fusion module to keep $T$ consistent with the robot's current state.

\textbf{Structured events and event trigger policy.} In our implementation, $T=\{t, m, \mathbf{i}, \mathtt{b}, \mathbf{z}\}$ is a structured record with timestamp $t$, event type $m$ (\eg, visual, audio, interruption, \etc), user intention $\mathbf{i}$, object bounding boxes $\mathtt{b}$, and visual description $\mathbf{z}$. Object detection runs at 10\,Hz and the interactive VLM at 1\,Hz; audio perception is triggered on user speech through VAD. The fusion module (\ie, event manager) runs when there is a new visual event or a valid user utterance.

\begin{figure*}
  \centering
  \includegraphics[width=\linewidth]{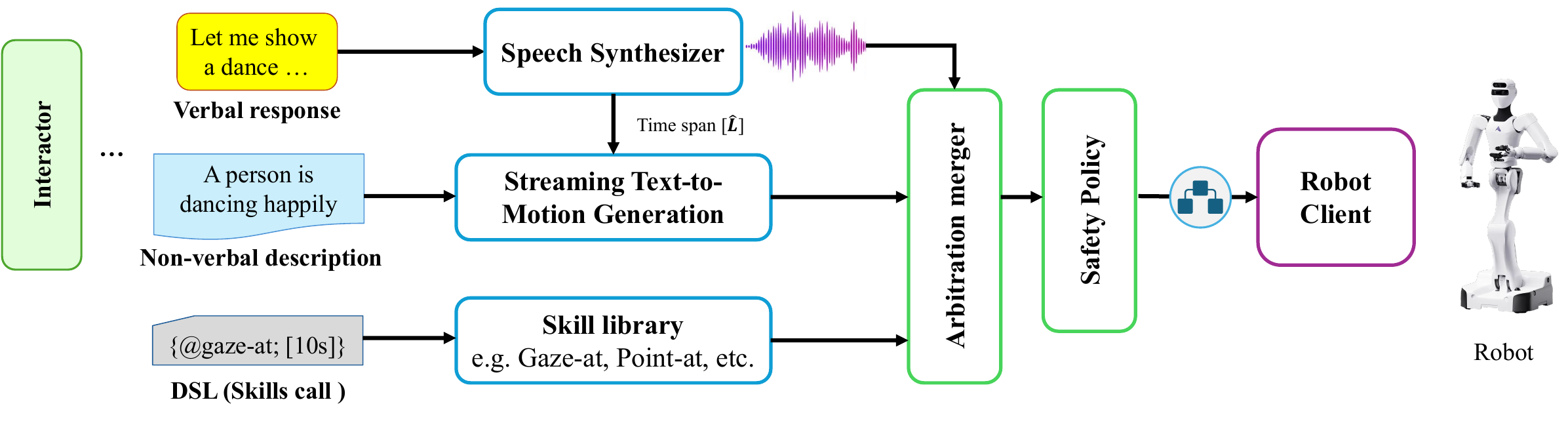}
  \caption{Speech-aligned motion realization in \eih{}. Sentence-level $\mathbf{r}_{nv}$ and duration $\hat{L}$ drive streaming T2M and online retargeting; skills and co-speech motion are merged by per-domain arbitration before jerk-limited tracking.}
  \label{fig:motion-realizer}
\end{figure*}

\subsection{Fast--slow interaction layer with shared context}

As illustrated in \cref{fig:architecture} (b), \eih{} adopts a dual-system architecture that couples a fast, reactive reflex model with a planning-oriented, context-aware deliberation model. When an event is activated (\ie, $e \ge e_0$, $e_0$ is the threshold), the reactive path operates as the real-time interaction loop: it continuously processes $T$ and produces low-latency multimodal responses. It integrates a streaming LLM for generating verbal responses $\mathbf{r}_v$ and non-verbal behavior descriptions $\mathbf{r}_{nv}$. 
Meanwhile, the deliberation model performs long-term reasoning over accumulated context using an agentic framework with episodic memory. It jointly observes the ongoing dialogue and visual scene to infer proactive actions, and injects the resulting intention signals into the reflex model to modulate verbal and non-verbal responses. This enables fast reactive responses while maintaining deliberate, context-aware proactivity.
The two paths share context $C$; only the fast path writes $\mathbf{r}_v$ and $\mathbf{r}_{nv}$ for the Speech Synthesizer and Motion Realizer.

\paragraph{Fast Reflex Model}
The Fast Reflex Model $M_F$ maintains the real-time interaction loop. We implement $M_F$ through a streaming LLM that generates multimodal responses conditioned on the current event $T$ and the last context $C_{k-1}$:

\begin{equation}
\begin{aligned}
\mathbf{r}_v, \mathbf{r}_{nv} &\sim p(\mathbf{r}_v, \mathbf{r}_{nv} | T, C_{k-1}) \\
C_k &\sim p(C_k | \mathbf{r}_v, \mathbf{r}_{nv}, C_{k-1})
\end{aligned}
\end{equation}

To enable the model to generate both appropriate verbal responses and non-verbal behaviors, the LLM must combine computational efficiency and fast inference with precise instruction following. This allows us to constrain verbal and non-verbal outputs via prompt engineering. Non-verbal behaviors are produced at the sentence level to remain consistent with the corresponding verbal responses.

\paragraph{Slow Deliberation Model}
Although the Fast Reflex Model enables fluent real-time interaction, human-like agents still need to exhibit proactive behavior in appropriate contexts. To this end, the Slow Deliberation Model performs social reasoning in parallel within an LLM agentic framework. However, slower inference can miss timely intervention opportunities, and continually growing dialogue, skill, and reasoning histories further exacerbate deliberation latency. The Slow Deliberation Model maintains long-horizon consistency via summarized histories and task progress, updating memory and producing higher-level plans when needed. This separation yields both sub-second reactivity (fast path) and long-context coherence (slow path).

\subsection{Expressive control with speech--action synchronization}

The expressive control layer unifies the Fast Reflex outputs---verbal response $\mathbf{r}_v$, sentence-level non-verbal description $\mathbf{r}_{nv}$, and a concurrent skill set $\mathcal{K}$ (\eg, look-at, point-at, \etc)---into online joint commands, as illustrated in \cref{fig:motion-realizer}.
\cref{fig:architecture}~(c) maps $\mathbf{r}_v$ to the Speech Synthesizer and $\mathbf{r}_{nv}$ to the Motion Realizer, then the Safety Policy; robot state returns to the SEIB.
We first estimate a speech-aligned motion duration $\hat{L}=\lambda(\mathbf{r}_v)$, then drive a streaming, training-free text-to-motion (T2M) model~\cite{zhao2026ardy} with $(\mathbf{r}_{nv},\hat{L})$.
We wrap soma-retargeter~\cite{soma-retargeter} into an online retargeter and keep collision feasibility in the spirit of cuRobo v2~\cite{sundaralingam2026curobov2}, which maps the resulting human motion to a robot pose $\{q(t_k)\}$, $q\in\mathbb{R}^{n_q}$ in a streaming manner.
Skills in $\mathcal{K}$ emit local controls in parallel. All sources are normalized into time-limited contributions, arbitrated per atomic domain, and tracked by a jerk-limited online trajectory generator (OTG)~\cite{berscheid2021ruckig} under robot constraints.

\paragraph{Streaming T2M and retargeting}
The sentence-level prompt $\mathbf{r}_{nv}$ and duration $\hat{L}$ enter streaming T2M~\cite{zhao2026ardy}, which emits human-motion sliding windows on a clip-monotonic timeline $t_k$.
The online retargeter~\cite{soma-retargeter} maps each window to robot poses $q(t_k)$ that remain self-collision feasible via collision spheres, following the feasibility role of cuRobo v2~\cite{sundaralingam2026curobov2}.
The controller plays this timeline with $\Delta t_k=t_{k+1}-t_k$; computation gaps between windows hold the last pose rather than writing wait time into $t_k$.
The mapped whole-body pose is split into per-domain patches instead of being executed as a single command.

\paragraph{Part-related per-domain arbitration}
We partition the robot into mutually exclusive atomic domains $\mathcal{D}=\{\mathrm{chassis}, \mathrm{torso},\mathrm{arm}_{L/R}, \mathrm{gripper}_{L/R}, \mathrm{head}\}$.
Source $i$ submits a contribution on domain $d\in\mathcal{D}$ at time $t$,
\begin{equation}\label{eq:ec-contrib}
c_i^{(d)}(t)=\bigl(\rho_i,\;x_i^{(d)},\;\tau_i\bigr),
\end{equation}
where $\rho_i$ is a fixed rank, $x_i^{(d)}$ is the domain target, and $\tau_i$ is a time-to-live (TTL). Expired contributions are dropped. On each tick and domain we select
\begin{equation}\label{eq:ec-arbitrate}
i^\star(d)=\arg\max_i\bigl(\rho_i,\;t_i^{\mathrm{prod}},\;\mathrm{id}_i\bigr),
\quad
x^\star(d)=x_{i^\star(d)}^{(d)},
\end{equation}
\ie, rank first, then production time, then source identity for a stable tie-break; we do not blend sources. A higher-rank skill such as look-at can therefore overwrite the head target of a co-speech gesture, while the torso and arms remain available to the co-speech gesture trajectory. When a domain TTL expires, that domain is removed from the output snapshot rather than guessed back to a nominal pose.

\paragraph{Jerk-limited OTG}
For each occupied domain, we seed the current state $(q,\dot q,\ddot q)$ and treat $x^\star(d)$ as a moving target. A jerk-limited OTG~\cite{berscheid2021ruckig} solves, at control period $\Delta t$,
\begin{equation}\label{eq:ec-otg}
\min~ t_{\mathrm{sync}} ~
\mathrm{s.t.}~
|\dot q_j|\le v_{\max},\;
|\ddot q_j|\le a_{\max},\;
|\dddot q_j|\le j_{\max}.
\end{equation}
Here $\dot q, \ddot q, \dddot q$ are velocity, acceleration, and jerk, respectively. Only position commands are issued; $\dot q$ and $\ddot q$ remain internal. On domain entry we re-seed from the latest robot state with zero velocity and acceleration to avoid a step from the current configuration. When limits bind, the command is allowed to slightly lag the co-speech gesture timestamp $t_k$. 

\subsection{Event-driven real-time inference}
\label{sec:inference}

The three layers above are scheduled by one outer loop, shown conceptually on the left of \cref{fig:teaser} and as a dataflow in \cref{fig:architecture}.
Each layer keeps an inner loop: perception is always on and only commits an event when the fused score crosses $e_0$; interaction then runs a fast--slow pair; expressive control tracks the robot continuously, but starts or stops skills in $\mathcal{K}$ only on a high-level command from the user or from the interaction layer.
\cref{alg:eih-inference} summarizes this schedule.

\begin{algorithm}[t]
\caption{Event-driven real-time inference in \eih{}}
\label{alg:eih-inference}
\begin{algorithmic}[1]
\Require streams $\mathbf{u},\mathbf{i},\mathbf{v}$; threshold $e_0$
\Ensure commands $\mathbf{c}$; speech $\mathbf{sp}$
\State $C\gets\emptyset$,\; $\mathcal{K}\gets\emptyset$,\; $\mathbf{s}\gets\mathbf{s}_0$
\While{the robot is running}
  \State \textcolor{green!40!black!55}{\textit{// Perception loop}}
  \State $e,T\gets\mathcal{F}_M\bigl(\mathcal{P}_A(\mathbf{u}),\,\mathbf{i},\,\mathcal{P}_V(\mathbf{v}),\,\mathbf{s}\bigr)$
  \If{$e\ge e_0$}
    \State write $T$ to the SEIB
    \State \textcolor{green!40!black!55}{\textit{// Interaction loop (fast--slow)}}
    \State $\mathbf{r}_v,\mathbf{r}_{nv}\sim M_F(T,C)$ \Comment{\textcolor{green!40!black!55}{fast}}
    \State $C\gets M_S(T,C)$ \Comment{\textcolor{green!40!black!55}{slow, parallel}}
    \State write $(\mathbf{r}_v,\mathbf{r}_{nv})$ to the SEIB
    \State issue high-level command $(\mathbf{r}_v,\mathbf{r}_{nv},\mathcal{K}^+)$
  \EndIf
  \State \textcolor{green!40!black!55}{\textit{// Expressive-control loop}}
  \If{a high-level command arrives from the user or from $M_F$}
    \State start / stop skills in $\mathcal{K}$ \Comment{\textcolor{green!40!black!55}{\eg, look-at, point-at}}
  \EndIf
  \If{$\mathcal{K}\neq\emptyset$ or a motion command is active}
    \State $\hat{L}\gets\lambda(\mathbf{r}_v)$
    \State $\{q(t_k)\}\gets\mathrm{Retarget}\bigl(\mathrm{T2M}(\mathbf{r}_{nv},\hat{L})\bigr)$
    \State $\mathbf{c},\mathbf{sp}\gets\mathrm{OTG}\bigl(\mathrm{Arbitrate}(\{q(t_k)\},\mathcal{K})\bigr)$
  \EndIf
  \State execute $(\mathbf{c},\mathbf{sp})$ and write $\mathbf{s}$ to the SEIB
\EndWhile
\end{algorithmic}
\end{algorithm}

Perception never blocks the other layers: if $e<e_0$, the outer loop skips interaction and leaves $\mathcal{K}$ unchanged.
The Slow Deliberation Model $M_S$ updates $C$ for planning and memory and may inject a skill request $\mathcal{K}^+$; the Fast Reflex Model $M_F$ remains the only path that must finish in the interaction tick.
On the control side, look-at, point-at, and similar skills persist until an explicit start/stop, while OTG continues to track the last arbitrated targets so that speech--action alignment is not reset between events.

% \begin{figure}[htbp]
%     \centering
%     \includegraphics[width=\linewidth]{figures/event-stream.pdf}
%     \caption{Event-driven stream across the three layers. Visual and user-audio cues are fused in perception; a committed event enters the fast--slow interaction loop and yields agent audio and motion.}
%     \label{fig:inference-event}
% \end{figure}

%% file: sections/04_experiments.tex
% !TEX root = ../main.tex
\section{Experiments}
\label{sec:experiments}

\subsection{Deployment and Implementation Details}

We implement \eih{} as an event-centric runtime loop in which each functional module runs as an independent plugin.
Modules communicate over gRPC with interfaces specified in Protocol Buffers, so they can be developed, deployed, and updated independently and replaced seamlessly when stronger components become available.
Audio perception uses a cascaded VAD~\cite{silero_vad} $+$ ASR~\cite{iflytek_asr} pipeline; VAD supplies barge-in candidates.
YOLO-World~\cite{cheng2024yoloworld} runs at 10\,Hz for geometric attributes of scene objects, people, and faces.
JoyAI-VL~\cite{yao2026joyai} is deployed on two NVIDIA A100 80\,GB GPUs at 1\,Hz and emits textual visual descriptions conditioned on user instructions.
A Qwen3.5 0.8B LLM~\cite{qwen3.5}, adapted via prompt engineering, serves as the Event Manager and as the input gate to the interaction module.

For dialogue quality under tight latency budgets we use Doubao Seed~2.0 Mini~\cite{seed2026seed2} as the fast reflex; for reasoning quality and long context we use DeepSeek-V4 Flash~\cite{deepseekai2026deepseekv4} as the slow deliberation model.
We carefully designed prompts for both the fast reflex model and the slow deliberation model. The fast reflex is constrained to emit short-sentence structured outputs covering reply text and co-speech gesture descriptions.

A streaming text-to-motion (T2M)~\cite{zhao2026ardy} with a sliding window of length 8 runs on a single NVIDIA RTX 5090 to keep motion latency low. To make the motion realizer efficient, we design an online motion retargeter based on soma retargeter~\cite{soma-retargeter}, with collision spheres in the spirit of cuRobo v2~\cite{sundaralingam2026curobov2}. Since this retargeter is designed for Unitree G1 (29 DoF), we rebuild the retargeting pipeline for the Astribot S1 (21 DoF). We fit and tune the collision spheres to obtain the self-collision matrix.
Speech synthesis uses the EdgeTTS API~\cite{edgetts} to balance voice selection, audio quality, and inference delay.
Within the safety policy, Ruckig trajectory generation~\cite{berscheid2021ruckig} is configured with angular velocity $\leq 1.5$\,rad/s, angular acceleration $6$\,rad/s$^{2}$, and angular jerk $30$\,rad/s$^{3}$.

We use an Astribot~S1~\cite{gao2025towards} as the experimental platform and acquire video and audio streams from its onboard cameras. 
We mount an additional wireless microphone to capture high-quality human speech while avoiding interference from the robot's own audio.
We adopt the camera on the head for capturing the visual stream at 10\,Hz. Each frame is resized to 640$\times$480, and JPEG-encoded with quality 30 for low-bandwidth online perception.
Robot audio and motion streams are chunk-aligned at 50\,Hz and transported over WebSocket. The onboard client controls the stereo speakers via L/R interleaving. Before sending the control signal to the actor, we upsample the control signal from 50\,Hz to 250\,Hz. 

The skill library $\mathcal{K}$ is an extensible collection of low-level, high-frequency robot control primitives.
Via the Robot Client, subscribed robot states and sensor streams are forwarded to the server, which executes these skills.
We currently implement: (1)~volume control and readout for the onboard stereo speakers; (2)~\emph{look-at}, which continuously orients the head toward a designated target; and (3)~\emph{point-at}, which coordinates head and arm poses to point at a designated target.
Updates to $\mathcal{K}$ are synchronized to the slow deliberation model so that it remains aware of the robot's available capabilities and can trigger skills according to interaction context.
Other capabilities, such as co-speech gestures and semantic gesture control, are realized by Text-to-Motion within the Motion Realizer and are managed through the unified event interface. The latency of \eih{} is $\sim 0.984$\,s depending on the ASR (0.071 \,s), LLM (0.601\,s), TTS API call (0.312\,s).

\subsection{Experimental Setup}
\label{sec:experiments:setup}
We answer three questions: (1)~After a spoken barge-in, can the runtime halt speech and motion and recover, relative to a turn-based controller that forbids mid-utterance cancel? (2)~How does the training-free motion realizer compare with existing co-speech models on the same robot? (3)~What do visual events and the slow deliberation path contribute under matched scripts?

\paragraph{Evaluation Metrics}
Following~\cite{wang2026robogesture}, we evaluate our method using four key metrics:
\textbf{Fr\'echet Gesture Distance (FGD)}~\cite{Yoon2020Speech} measures the similarity between the distributions of generated and real motions. A pre-trained autoencoder is used to embed motion sequences into a latent space, where the distributional discrepancy between generated and real motions is measured using the Fr\'echet distance. To measure the FGD in Astribot S1 motion space directly, we retrain the autoencoder on the motion-retargeted version of Seamless Interaction dataset~\cite{agrawal2025seamless}. Hyperparameters follow the same setting as~\cite{Yoon2020Speech}.
\textbf{Beat Consistency (BC)}~\cite{liu2024emage} quantifies the synchronization between speech and motion by measuring the temporal alignment between audio onsets and motion beats, following the beat-alignment score of~\cite{Li2021AIST}. The motion beats are identified as local minima of the upper-body joint velocities.
\textbf{Diversity (DIV)}~\cite{wang2026robogesture} measures the variability of the generated motions. Specifically, we compute the pairwise $L_1$ distance between $N$ generated motion clips and report the average distance over all pairs.
\textbf{Collision Rate (CR)} measures the physical plausibility of the generated motions. We employ Blender to detect self-collisions between different components of the robot mesh.

\paragraph{Compared Methods}
We compare our method against four recent state-of-the-art approaches with publicly available pretrained checkpoints. 
1) \textbf{DiffSHEG}~\cite{chen2024diffsheg} introduces a diffusion-based co-speech motion generation Transformer for synchronized 3D expression and gesture generation, with a uni-directional information flow from expression to gesture and an outpainting-based strategy for long-sequence generation. 
2) \textbf{SemTalk}~\cite{zhang2025semtalk} separately learns base rhythmic motions and sparse semantic motions, and then adaptively fuses them to produce semantically enriched co-speech motion. 
3) \textbf{Semantic Gesticulator (SemGest)}~\cite{zhang2024semantic} combines an LLM-based generative retrieval framework for retrieving semantically appropriate gesture candidates from a motion library with a GPT-style generative model for rhythmically coherent gestures. 
4) \textbf{MIBURI}~\cite{mughal2026miburi} presents an online causal framework for real-time generation of expressive full-body gestures and facial expressions, using body-part-aware motion codecs and autoregressive generation conditioned on LLM-based speech-text embeddings.

These methods emit human (SMPL-X) motion rather than robot joint commands.
We retarget their outputs through our soma-retargeter pipeline onto Astribot~S1 so that all methods are scored in the same 21-DoF embodiment.
Importantly, our Motion Realizer is training-free; therefore, we directly use the official pretrained checkpoints released by each method without any additional fine-tuning or adaptation.

\begin{figure*}[ht]
\centering
\includegraphics[width=\textwidth]{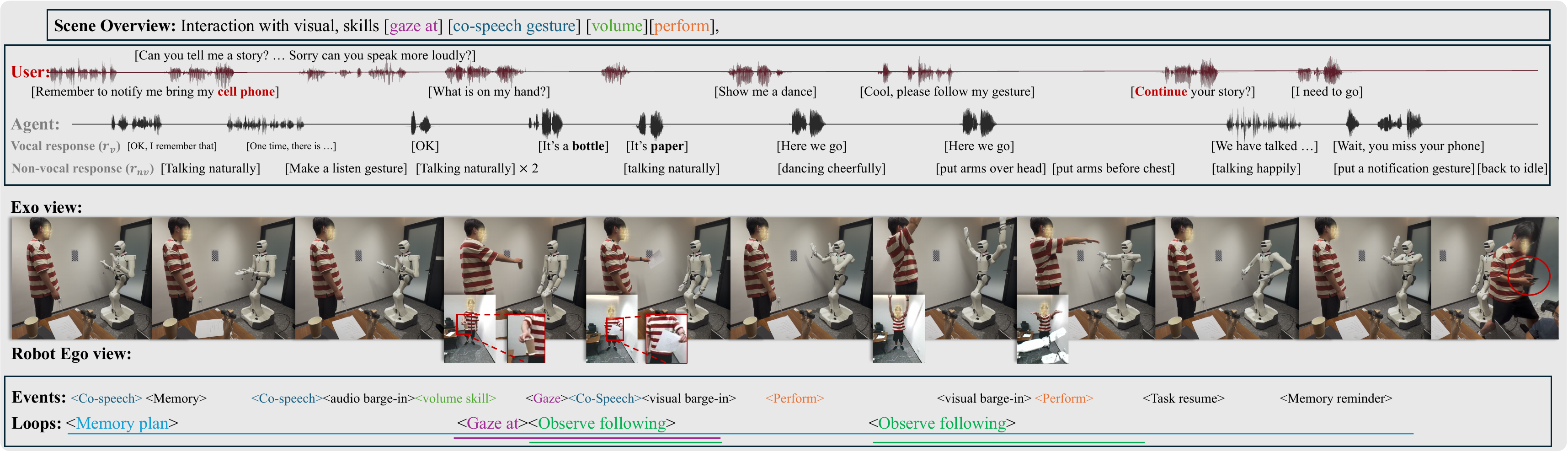}
\caption{Overall real-time \eih{} interaction on Astribot~S1 across storytelling, audio/visual barge-in, skill execution, visual event handling, and slow deliberation.
From top to bottom: a scene overview that highlights key interaction events; the streaming user speech together with the robot's time-aligned verbal replies ($\mathbf{r}_v$) and non-verbal actions or skill calls ($\mathbf{r}_{nv}$); temporally aligned third-person (exo) frames and the corresponding robot ego-view frames of the interactant; and the logged system events with the start and end times of background skill loops.
The session shows that \eih{} supports full-duplex real-time feedback, proactive reply insertion, and rich human--robot interaction through vision, speech, and multiple skills.
Please zoom in for details.}
\label{fig:overall_demo}
\end{figure*}

\paragraph{Task and Scenarios}
\cref{fig:overall_demo} shows the deployed loop on Astribot~S1 across interrupt recovery, visual reference, and skill follow-ups. To evaluate \eih{}, a small live cohort ($N=20$) completes three short scripts on Astribot~S1. 
The same participants can complete all three.

\textbf{S1 (interrupt recovery).}
The robot explains a poster while the user inserts a backchannel that should not cancel speech, an explicit correction that should halt and repair, and a mid-turn topic switch.
The turn-based control disables mid-utterance cancel.
Primary metrics come from traces: halt of TTS and motion, whether a repair is issued, and wall-clock recovery delay.
Participants optionally rate interruption timeliness and recovery naturalness (1--5).

\textbf{S2 (visual event).}
Two similar objects sit on the table; the user may say only ``this''/``that'' while pointing, or interrupt mid-explanation with a visual change.
The control drops visual-event commits (language-only).
We score whether the referent or visual interrupt is handled.

\textbf{S3 (slow deliberation).}
A short follow-up needs retained context or a skill in $\mathcal{K}$ (\eg, look-at or point-at on an object named earlier).
The control disables the slow model $M_S$ (fast path only).
We score whether the skill or context is applied, not open-ended proactivity.

\subsection{Results}

\begin{figure}[htbp]
  \centering
  \includegraphics[width=\linewidth]{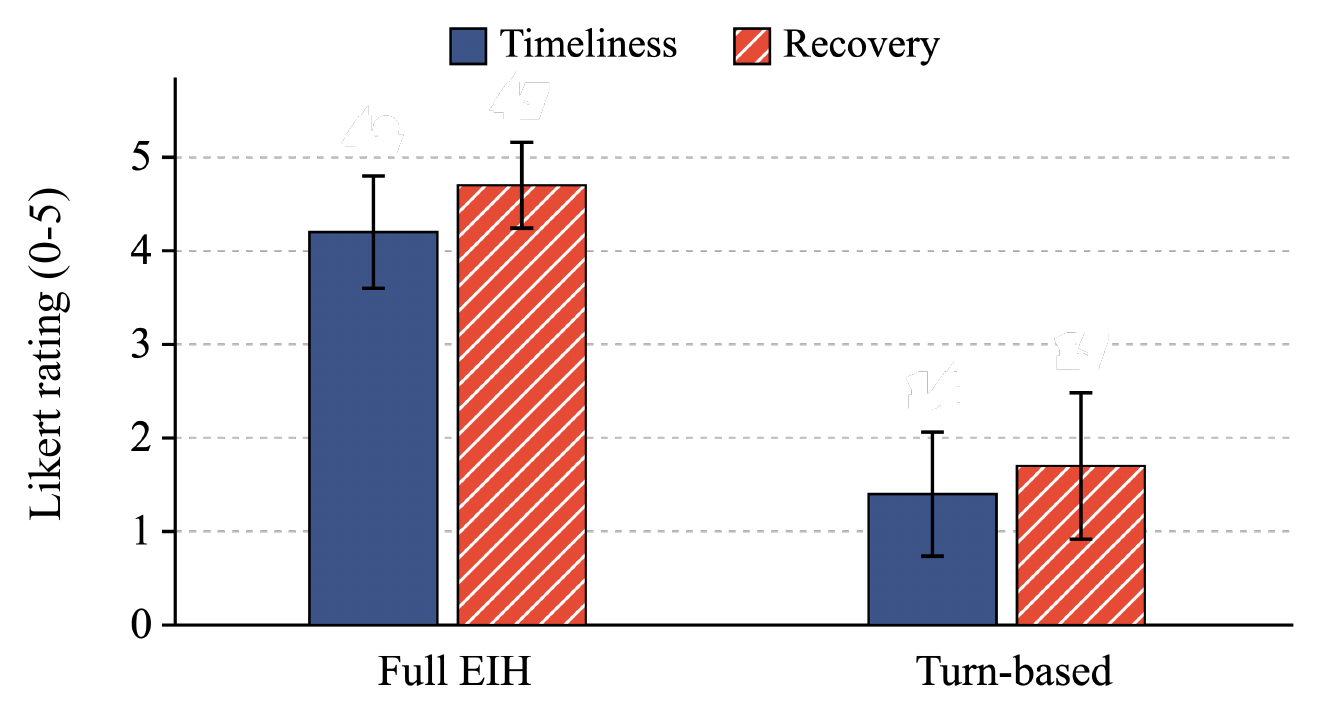}
  \caption{\textbf{S1 ratings.}
  Full \eih{} versus turn-based on interruption timeliness and recovery naturalness (1--5; higher is better).
  Small live cohort; bars show mean$\pm$SD.}
  \label{fig:overall_likert}
\end{figure}

\paragraph{Overall Performance Evaluation}
We first ask whether the deployed loop can halt and recover under S1 (Q1).
A small live cohort compares full \eih{} with a turn-based control that forbids mid-utterance cancel.
\cref{fig:overall_likert} reports optional ratings of interruption timeliness and recovery naturalness.
Table~\ref{tab:overall} reports halt success, repair success, and recovery delay from traces.
Visual-event and slow-path ablations are in Table~\ref{tab:ablation}; co-speech quality is in the next subsection.

\begin{table}[htbp]
  \caption{S1 interrupt recovery from traces.
  Turn-based forbids mid-utterance cancel, so halt and recovery delay are undefined.}
  \label{tab:overall}
  \centering
  \small
  \setlength{\tabcolsep}{3pt}
  \begin{tabular}{@{}lcc@{}}
    \toprule
    \textbf{Metric} & \textbf{Full} & \textbf{Turn-based} \\
    \midrule
    Halt success [\%] $\uparrow$ &
      96.0 & N/A \\
    Repair success [\%] $\uparrow$ &
      83.3 & 12.5 \\
    Recovery delay [ms] $\downarrow$ &
      1750 & N/A \\
    % Timeliness / recovery (0--5) $\uparrow$ &
      % 4.20 / 4.67 & 1.33 / 1.67 \\
    \bottomrule
  \end{tabular}\\[2pt]
\end{table}

\begin{table}[htbp]
  \caption{Scripted ablations on the same cohort [\%].
  Visual-event off: we use language-only in S2.
  Slow off: we use fast path only on S3.}
  \label{tab:ablation}
  \centering
  \small
  \setlength{\tabcolsep}{3pt}
  \begin{tabular}{@{}lccc@{}}
    \toprule
    \textbf{Metric} & \textbf{Full} & \textbf{w/o visual-event} & \textbf{w/o slow} \\
    \midrule
    S2 referent / visual interrupt $\uparrow$ &
      97.5 & 0.0 & 89.0 \\
    S3 skill or context applied $\uparrow$ &
      100.0 & 95.0 & 67.5 \\
    \bottomrule
  \end{tabular}\\[2pt]
\end{table}

\paragraph{Compared to the Baselines}
We evaluate all methods on $100$ English utterances ($5$--$15$\,s each) from the BEAT2 dataset~\cite{liu2024emage} that vary in emotion, scene, and implied co-speech semantics, using audio recognition to convert to text in our system.
Audio-driven baselines receive the resulting waveforms (and transcripts when required); \eih{} receives per-sentence Text-to-Motion prompts whose durations follow the audio duration. 

\begin{table}[htbp]
  \centering
  \caption{Comparison of co-speech motion on $100$ shared English utterances from BEAT2, after retargeting to Astribot~S1.
  FGD and CR: lower is better; BC: closer to GT is better; DIV: higher is better.
  BC subscripts report $\Delta=|\mathrm{BC}-\mathrm{BC}_{\mathrm{GT}}|$.
  Best per column in \textbf{bold}. Second best in \underline{underline}.}
  \label{tab:sota_comparison}
  \setlength{\tabcolsep}{3.5pt}
  \begin{tabular}{lcccc}
  \toprule
  Method & FGD $\downarrow$ & BC $\to$ & DIV $\uparrow$ & CR $\downarrow$ \\
  \midrule
  GT (reference) & 0.00 & 0.154 & 0.799 & 0.05 \\
  DiffSHEG~\cite{chen2024diffsheg} & 96.07 & $0.135_{\Delta 0.019}$ & 0.410 & \underline{0.04} \\
  SemTalk~\cite{zhang2025semtalk} & \underline{68.08} & $0.208_{\Delta 0.054}$ & 1.563 & 0.06 \\
  SemGest~\cite{zhang2024semantic} & 102.84 & $\mathbf{0.144}_{\Delta 0.010}$ & 1.383 & 0.09 \\
  MIBURI~\cite{mughal2026miburi} & \textbf{48.77} & $0.212_{\Delta 0.058}$ & \underline{1.568} & 0.05 \\
  \midrule
  \eih{} w/o OTG \& w/o CF & 74.33 & $\underline{0.138}_{\Delta 0.016}$ & \textbf{1.572} & 0.07 \\
  \eih{} w/o OTG & 78.85 & $0.136_{\Delta 0.018}$ & 1.470 & \textbf{0.00} \\
  \eih{} (ours) & 81.36 & $0.131_{\Delta 0.023}$ & 1.398 & \textbf{0.00} \\
  \bottomrule
  \end{tabular}
\end{table}

Table~\ref{tab:sota_comparison} tests whether a training-free realizer can sit on the same robot as audio-driven co-speech models without a new generator.
Because prompts are sentence-level rather than locked to audio onsets, beat alignment trails the best onset-trained baseline (SemGest $\Delta 0.010$ vs.\ $0.023$ for full \eih{}).
Jerk-limited OTG and collision filtering (CF) trade distributional fidelity for feasible tracking: FGD rises from 74.33 to 81.36, still above MIBURI (48.77), while collision rate falls to $0.00$ against $0.05$--$0.09$ for retargeted human motion, including GT.
Prompt-conditioned T2M keeps diversity above GT (1.398 vs.\ 0.799) instead of collapsing to beat-only motion (DiffSHEG 0.410).
The protocol therefore supports the runtime claim: existing realizers can be scheduled and gated on-robot, at a cost on purely acoustic FGD and BC that the table makes explicit.

%% file: sections/05_conclusion.tex
% !TEX root = ../main.tex
\section{Conclusion}
\label{sec:conclusion}

We presented \eih{}, an event-centric runtime---not a new foundation model---that turns asynchronous audio, vision, and instruction streams into typed events, handles barge-in and visual interrupts on a fast path, and couples speech with motion through a timeline, per-domain arbitration, and a safety gate.
Traces against a turn-based control (no mid-utterance cancel) probe halt and recovery; scripted ablations isolate visual events and the slow path.
A training-free motion realizer, after retargeting to the same body, is comparable to existing co-speech pipelines on physical plausibility, at a cost on acoustic FGD and beat alignment.

Porting to a new robot remains costly: each new robot or gateway still needs retargeting, collision models, and skill adapters, and local vision and motion microservices occupy multiple GPUs, so the sidecar is hard to run onboard.
The live cohort is small, and we do not report a large observer study.
A next step is recursive self-improvement of the skill library and the slow path from replayable traces, under the same event, interrupt, and safety contracts.